\pdfoutput=1
\documentclass[letterpaper]{article} 
\usepackage[preprint]{aaai2027}  
\usepackage[hyphens]{url}  
\usepackage{graphicx} 
\usepackage{natbib}  
\usepackage{caption} 
\usepackage{algorithm}
\usepackage{algorithmic}
\usepackage{amsmath}
\usepackage{amssymb}
\usepackage{tabularx}
\usepackage{array}
\usepackage{multirow}

\usepackage{newfloat}
\usepackage{listings}
\DeclareCaptionStyle{ruled}{labelfont=normalfont,labelsep=colon,strut=off} 
\floatstyle{ruled}
\newfloat{listing}{tb}{lst}{}
\floatname{listing}{Listing}

\usepackage{booktabs}

\title{Towards Few-Shot Sign Language Recognition}

\author{
    Haoran Chen\textsuperscript{\rm 1,\rm 3,\rm 4}\equalcontrib,
    Rui Zhao\textsuperscript{\rm 1,\rm 3,\rm 4}\equalcontrib,
    Yang Zhang\textsuperscript{\rm 2,\rm 5},
    Yuegan Yi\textsuperscript{\rm 1,\rm 3,\rm 4},\\
    Xuewen Zhong\textsuperscript{\rm 1,\rm 3,\rm 4}, 
    Tanzhuo Yang\textsuperscript{\rm 2,\rm 3,\rm 4}, 
    Yidong Chen\textsuperscript{\rm 1,\rm 3,\rm 4,\rm 5}\corresponding
}

\affiliations{
    \textsuperscript{\rm 1}School of Informatics, Xiamen University, China\\
    \textsuperscript{\rm 2}Institute of Artificial Intelligence, Xiamen University, China\\
    \textsuperscript{\rm 3}Key Lab of Digital Protection and Intelligent Processing of Intangible Cultural Heritage of Fujian-Taiwan (XMU), Ministry of Culture and Tourism, China\\
    \textsuperscript{\rm 4}National Language Resources Monitoring and
    Research Center for Education and Teaching Media, Xiamen University, China\\
    \textsuperscript{\rm 5}Key Laboratory of Multimedia Trusted Perception and
    Efficient Computing, Ministry of Education of China, Xiamen University, 361005, P.R. China\\
    \{haoranchen, zhsqzr\}@stu.xmu.edu.cn, ydchen@xmu.edu.cn
}

\begin{document}

\maketitle

\begin{abstract}

Isolated sign language recognition (SLR) typically assumes a fixed gloss vocabulary with sufficient labeled videos for each category. However, emerging concepts and domain-specific applications often introduce new glosses for which only a few labeled examples are available. Existing few-shot recognition protocols mainly evaluate models over small candidate sets, such as 5-way or 10-way classification, which may substantially underestimate the difficulty of SLR over large gloss vocabularies. 
In this work, we investigate \emph{high-way few-shot SLR}, where each unlabeled sign video must be distinguished from a large number of candidate glosses. 
Our analysis shows that recognition accuracy consistently decreases as the candidate set grows, with visually similar competing glosses increasingly displacing the ground-truth gloss from the top prediction. Current multimodal large language models also struggle in this setting, with the best-performing model achieving only 13.75\% accuracy under 200-way zero-shot recognition. 
To address these challenges, we propose Ordered Local-Consistency Transductive Prototype Refinement (OLC-TPR), which represents signs using complementary global and temporally ordered local features and jointly refines their class prototypes through local-guided, class-balanced assignments. Experiments on CNSL and WLASL demonstrate that OLC-TPR consistently outperforms existing few-shot methods across 50-, 100-, and 200-way settings. It improves average accuracy by 2.19 and 8.55 percentage points, respectively, with gains increasing to 4.75 and 11.39 points under the most challenging 200-way 1-shot setting.

\end{abstract}


\begin{figure}[!t]
\centering
\includegraphics[width=\linewidth]{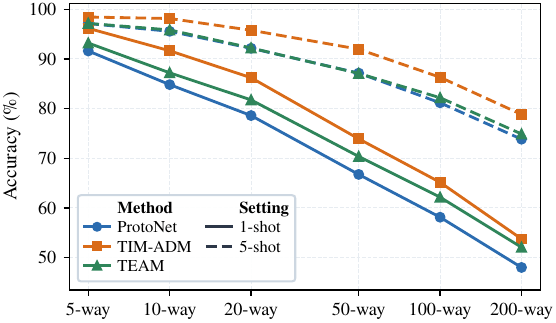}
\caption{
As the number of candidate glosses increases, all representative methods, e.g., ProtoNet~\cite{snell2017prototypical}, TIM-ADM~\cite{boudiaf2020transductive}, and TEAM~\cite{lee2025temporal}, exhibit consistent accuracy degradation, with a more pronounced decline under the 1-shot setting.
These results reveal the intensified candidate competition in high-way few-shot SLR.
}
\label{fig:way_scaling}
\end{figure}

\section{Introduction}

Isolated sign language recognition (SLR) aims to classify isolated sign videos into their corresponding gloss labels, requiring models to distinguish fine-grained articulatory patterns that convey different meanings by body posture, hand shape, motion trajectory, and other articulatory cues. As a fundamental task in sign language understanding, SLR plays an important role in advancing the field and supporting a broad range of practical applications, including sign spotting~\cite{liTransferringCrossDomainKnowledge2020a, momeniAutomaticDenseAnnotation2022a, varolScalingSignSpotting2022}, sign video retrieval~\cite{duarteSignLanguageVideo2022, chengCiCoDomainAwareSign2023, jiangSignCLIPConnectingText2024}, continuous sign language recognition~\cite{cihancamgozSignLanguageTransformers2020, weiImprovingContinuousSign2023a, zhaoBESTBERTPretraining2023}, sign language translation~\cite{camgozNeuralSignLanguage2018, duarteHow2SignLargeScaleMultimodal2021, zhouImprovingSignLanguage2021, zhaoConditionalVariationalAutoencoder2024, fuSignerDiversitydrivenData2024a, zhangDynamicFeatureFusion2025, laiSelectiveContrastiveLearning2026a, zhaoVariationalSignLanguage2026, zhaoVariationalNearestNeighbor2026, yaoRetrievalAugmentedSignLanguage2026, raoSignRAGUnifiedRetrievalAugmented2026}, and sign language production~\cite{zuoSimpleBaselineSpoken2024, zuoSignsTokensRetrievalEnhanced2025, yeHybridAutoregressiveDiffusionModel2026}.

In typical SLR scenarios, the recognition is performed by mapping predefined sign videos to a fixed gloss vocabulary.
Existing studies have devoted considerable effort to learning more discriminative spatiotemporal representations~\cite{lee2023human}, modeling fine-grained articulatory movements~\cite{hu2021signbert}, and improving robustness to variations in signers, viewpoints, and backgrounds~\cite{sincan2021chalearn,dinh2025multiview}, thereby steadily improving recognition performance within established vocabularies. 
Although these advances have substantially improved SLR development within established vocabularies, emerging concepts and domain-specific applications may require existing SLR models to precisely recognize new glosses not included in their original training vocabularies.
In practice, due to the linguistic nature of sign language, certain sign language datasets may involve large vocabularies with thousands of glosses. For example, WLASL~\cite{li2020word} contains 2,000 American Sign Language (ASL) glosses and CNSL~\cite{jin2025cnsl, zhaoCNSLbenchBenchmarkingSign2026a} contains 6,707 Chinese Sign Language (CSL) glosses. 
Collecting sufficient videos for each new gloss requires qualified signers, repeated recordings, and reliable gloss-level annotation, while visually similar signs may differ only in subtle handshape, orientation, location, or movement patterns.
Few-shot SLR addresses this setting by learning to recognize novel glosses from limited labeled examples (\S~\ref{sec_few_shot_slr_formulation}).
However, conventional few-shot protocols typically evaluate models using only 5 or 10 candidate classes~\citep{cao2020fewshot, perrett2021temporal, wang2022hybrid, lee2025temporal}.
This low-way setting differs substantially from SLR, whose full vocabulary may contain thousands of glosses. 
As the candidate set expands, the likelihood of encountering competing glosses with similar overall appearance but different short-term articulatory cues also increases.
This creates intensified candidate competition and may expose the limitations of few-shot methods that rely primarily on globally aggregated video representations.
To examine this issue, we reproduce several representative few-shot methods and increase the number of candidate glosses from 5 to 200. 
As illustrated in Figure~\ref{fig:way_scaling}, the recognition accuracy of every evaluated method consistently decreases as the candidate set grows, indicating that conventional low-way evaluations may substantially underestimate the difficulty of few-shot SLR under larger candidate sets.

In this work, we first investigate few-shot SLR under large candidate gloss sets and diagnose the failure patterns (\S~\ref{sec_failure_diagnosis}). 
Our analysis shows that competing glosses increasingly displace the ground-truth gloss from the top prediction, even though the ground-truth gloss often remains among the highest-ranked candidates.
We further find that, as the candidate set grows, an increasing proportion of recognition errors is associated with fine-grained local visual similarities between unlabeled videos and labeled examples from competing glosses.
Moreover, current multimodal large language models (MLLMs), despite their general zero-shot and few-shot capabilities, also perform poorly in this setting, with the best-performing model achieving only 13.75\% accuracy under the 200-way setting (\S~\ref{sec_exp_mllms}).
These findings show that high-way few-shot SLR remains challenging for both specialized few-shot methods and general-purpose MLLMs, particularly when candidate competition is intensified by subtle local visual similarities.
Building on these findings, we propose Ordered Local-Consistency Transductive Prototype Refinement (OLC-TPR) (\S~\ref{sec_TPR}).
OLC-TPR represents each sign using complementary global features and temporally ordered local features, preserving subtle articulatory differences that may be obscured by global pooling. 
It then refines global and local class prototypes via class-balanced assignments, using index-aligned local assignments to guide global updates and suppress unreliable updates from visually similar competing glosses.
Experiments on WLASL and CNSL demonstrate that OLC-TPR consistently outperforms all compared methods across 50-, 100-, and 200-way settings. It improves the average recognition accuracy by 2.19\% on CNSL and by 8.55\% on the more challenging WLASL dataset. 
Notably, gains widen in the most challenging 200-way 1-shot setting, reaching 11.39\% on WLASL and 4.75\% on CNSL.

The main contributions are summarized as follows:





\begin{itemize}

    \item We introduce \textbf{High-Way Few-Shot SLR}, which evaluates few-shot recognition over 50, 100, and 200 candidate glosses. Through systematic failure diagnosis, we show that increasing the candidate set intensifies top-rank displacement and local visual confusion, while current MLLMs also struggle in this setting.

    \item We propose \textbf{OLC-TPR}, which combines complementary global and temporally ordered local representations with local-guided transductive prototype refinement to mitigate unreliable updates from visually similar glosses.
    
    \item Extensive experiments on WLASL and CNSL show that OLC-TPR achieves the best results across all 18 way--shot configurations. It improves average accuracy by 8.55 and 2.19 percentage points on WLASL and CNSL, respectively, with pronounced gains of 11.39 and 4.75 points under the challenging 200-way 1-shot setting.

\end{itemize}

\begin{figure*}[t]
\centering
\includegraphics[width=0.48\textwidth]{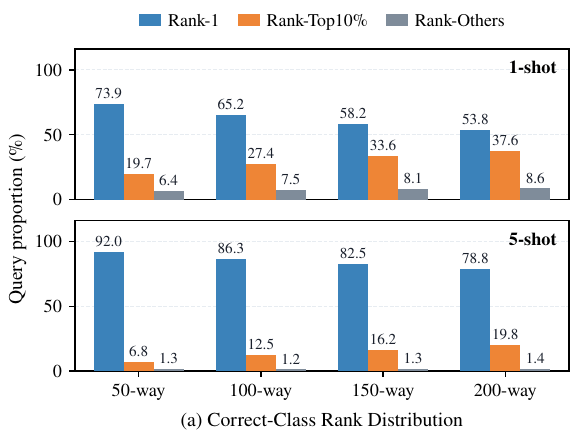}
\hfill
\includegraphics[width=0.48\textwidth]{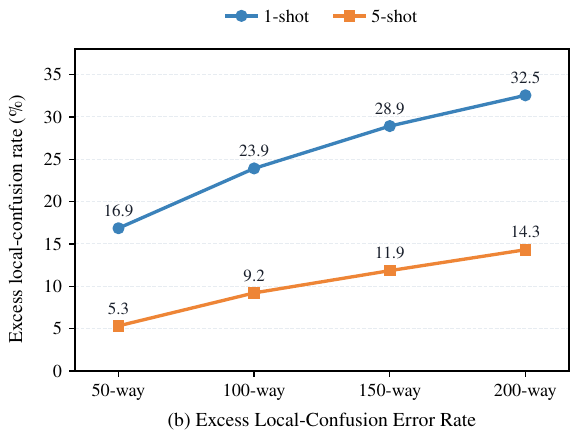}
\caption{
High-way failure diagnosis on WLASL using TIM-ADM.
(a) Correct-class rank distribution, where Rank-Top10\% covers ranks 2 through the top 10\% of the candidate list, and Rank-Others covers the remaining lower ranks.
(b) Excess local-confusion error rate after subtracting a baseline estimated from 20 randomly sampled negative classes. Local similarity is computed by symmetric Chamfer matching between query tokens and support-derived class token prototypes.
}
\label{fig:failure_diagnosis} 
\end{figure*}

\section{Preliminary}\label{sec_preliminary}

\subsection{Few-Shot SLR}\label{sec_few_shot_slr_formulation}
 
We formulate few-shot SLR following the standard episodic protocol. Given an SLR dataset $\mathcal{D}$, we divide its gloss vocabulary $\mathcal{C}$ into disjoint base $\mathcal{C}_{\mathrm{base}}$ and novel gloss sets $\mathcal{C}_{\mathrm{novel}}$:
\begin{equation}
\mathcal{C}
=
\mathcal{C}_{\mathrm{base}}
\cup
\mathcal{C}_{\mathrm{novel}},
\qquad
\mathcal{C}_{\mathrm{base}}
\cap
\mathcal{C}_{\mathrm{novel}}
=
\emptyset.
\end{equation}
The base set is used for model training, whereas the novel set is reserved for evaluating recognition on novel glosses unseen during training. 
During evaluation, multiple episodes are randomly sampled from $\mathcal{D}_{\mathrm{novel}}$. 
For each episode $\tau$, $N$ glosses are randomly sampled to form the candidate gloss set $\mathcal{C}_{\tau}\subset\mathcal{C}_{\mathrm{novel}}$, where $|\mathcal{C}_{\tau}|=N$. 
For each candidate gloss, $K+V$ videos are randomly sampled, with $K$ and $V$ videos assigned to the support and query sets, respectively:
\begin{equation}
\mathcal{S}_{\tau}
=
\left\{(v_i^{s},y_i^{s})\right\}_{i=1}^{N \times K},
\qquad
\mathcal{Q}_{\tau}
=
\left\{(v_j^{q},y_j^{q})\right\}_{j=1}^{N \times V},
\end{equation}
where $v$ denotes a sign video and $y\in\mathcal{C}_{\tau}$ is its gloss label.
This procedure forms an $N$-way $K$-shot episode. The support labels are provided to the model, whereas the query labels are withheld during prediction and used only for evaluation. Using the labeled support set $\mathcal{S}_{\tau}$, the model assigns each query video in $\mathcal{Q}_{\tau}$ to one of the glosses in $\mathcal{C}_{\tau}$. We report the mean recognition accuracy over 
all evaluation episodes.

\subsection{Failure Diagnosis under High-Way Evaluation}
\label{sec_failure_diagnosis}

Few-shot SLR accuracy consistently declines as the number of candidate glosses increases (Figure~\ref{fig:way_scaling}).
To diagnose this degradation, we analyze TIM-ADM~\cite{boudiaf2020transductive} under the same evaluation settings.

Figure~\ref{fig:failure_diagnosis}(a) shows the rank distribution of the ground-truth gloss.
As the way increases, the accuracy (Rank-1) decreases markedly, while more ground-truth glosses fall within the remaining top 10\% of candidates.
Meanwhile, the proportion ranked outside the top 10\% (Rank-Others) increases only slightly in the 1-shot setting and remains nearly unchanged in the 5-shot setting.
This pattern, in which the ground-truth gloss generally remains among the most plausible candidates but is increasingly overtaken by competing glosses, indicates that high-way evaluation primarily introduces top-rank displacement rather than complete recognition failure.

The class prototypes used for recognition are constructed from globally aggregated video representations, whereas subtle articulatory cues often occur within short temporal segments and may be weakened during global aggregation.
This near-miss pattern therefore suggests that \emph{global features preserve coarse sign-level relevance but may fail to resolve fine-grained differences among competing glosses.}

To examine this hypothesis, we further analyze whether top-rank displacement is increasingly associated with local visual similarities between query videos and competing classes.
For each misclassified query, we compare its fine-grained token-level similarities to the support-derived token prototypes of the predicted and ground-truth classes.
Local similarity is computed using symmetric Chamfer~\citep{kordopatis2019visil} matching in both directions (Appendix~B).
A query is counted as a local-confusion error when its similarity to the predicted class is no lower than that to the ground-truth class.
To discount incidental matches, we subtract a baseline estimated from 20 randomly sampled negative classes.
The resulting excess local-confusion error rate increases from 16.9\% to 32.5\% in the 1-shot setting and from 5.3\% to 14.3\% in the 5-shot setting as the way increases from 50 to 200 (Figure~\ref{fig:failure_diagnosis}(b)).
These results indicate that expanding the candidate set introduces more competing glosses with locally similar visual patterns, increasing their likelihood of displacing the ground-truth gloss from Rank-1.
Overall, globally aggregated representations preserve coarse relevance but become increasingly insufficient for resolving fine-grained local competition in high-way few-shot SLR.

\begin{figure*}[th]
\centering
\includegraphics[width=\textwidth]{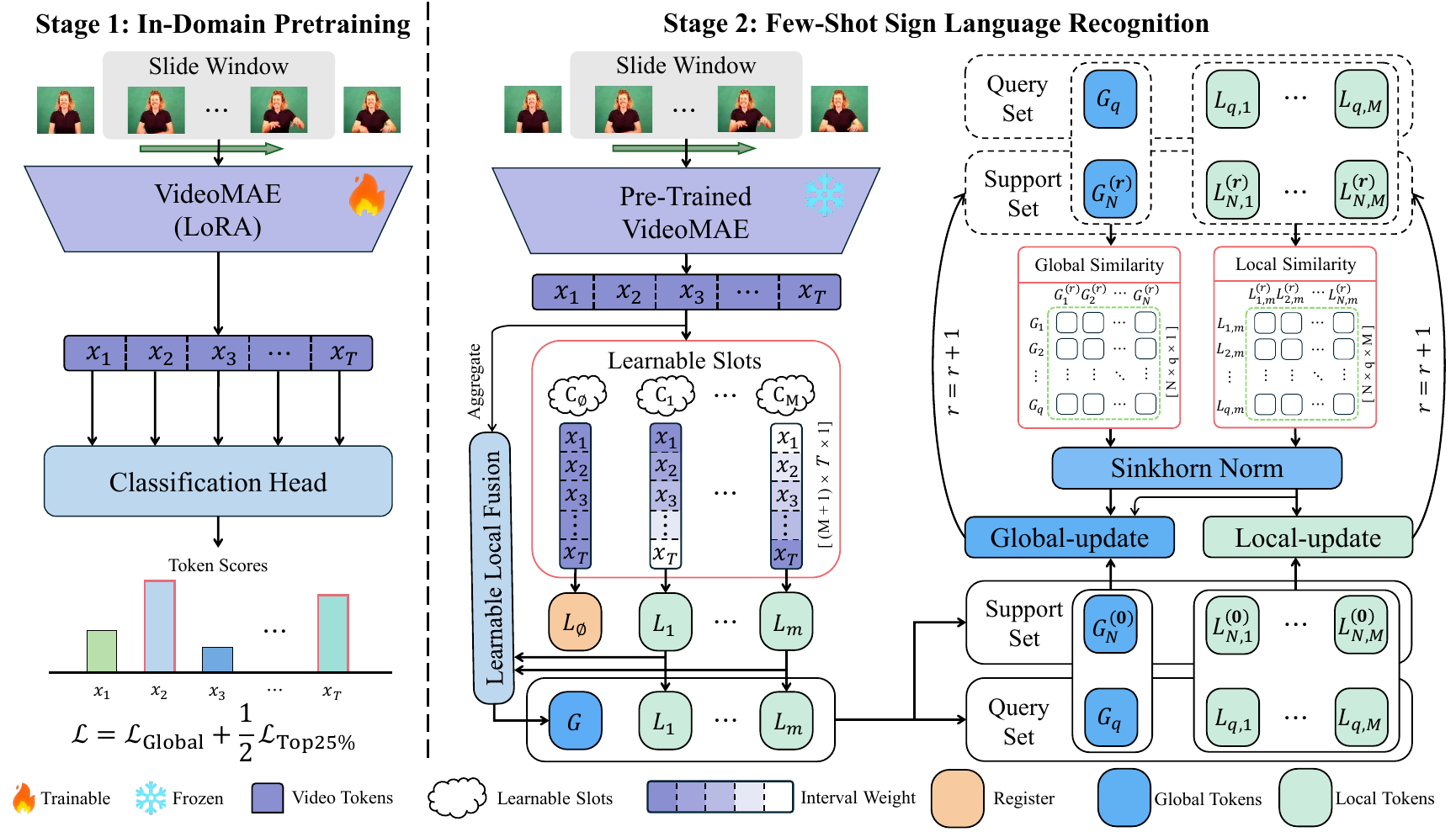}
\caption{
Overview of the proposed framework.
In Stage 1, VideoMAE is adapted to sign videos through LoRA fine-tuning on the base data.
In Stage 2, the adapted VideoMAE encoder is frozen to extract temporal token features.
OLC-TPR constructs global and ordered local representations and iteratively performs global and index-aligned local matching, class-balanced assignments, and prototype refinement.
The refined global and local matching scores are combined for final recognition.
}
\label{fig:framework}
\end{figure*}

\section{Method}

Figure~\ref{fig:framework} illustrates our two-stage framework. First, we adapt a pretrained VideoMAE encoder to base-class sign videos via LoRA and freeze it to extract temporal token features. Building on these features, OLC-TPR constructs complementary global and temporally ordered local representations, and iteratively refines their class prototypes via local-guided, class-balanced assignments for few-shot recognition.

\subsection{In-Domain Pretraining}

To specialize a pretrained VideoMAE encoder for fine-grained sign motions, we adapt it on the base set $\mathcal{D}_{\mathrm{base}}$ via LoRA. Each video is sampled or padded to 64 frames and split into overlapping 16-frame windows (stride~8).

During adaptation, a shared classification head predicts the gloss label for each temporal token. To supervise holistic temporal context while emphasizing key articulatory segments,  the objective combines the mean classification loss over all tokens and the top-$25\%$ most confident ones:
\begin{equation}
\mathcal{L}
=
\mathcal{L}_{\mathrm{Global}}
+
\frac{1}{2} \mathcal{L}_{\mathrm{Top25\%}}.
\label{eq:adapt_loss}
\end{equation}
After pretraining, we discard the classification head, freeze the adapted encoder, and extract offline temporal token sequences for subsequent episodic training and evaluation.

\subsection{Ordered Local-Consistency Transductive Prototype Refinement}\label{sec_TPR}

\paragraph{Ordered Local Representation Extraction.}
Given an offline temporal token sequence $X = [x_1, \ldots, x_T] \in \mathbb{R}^{T \times D}$, we introduce $M$ learnable local slots $\{c_m\}_{m=1}^{M}$ ($c_m \in \mathbb{R}^D$) and a learnable null slot $c_\varnothing \in \mathbb{R}^D$. Each local slot is anchored to a learnable temporal interval to extract localized features consistently across videos. In contrast, the temporally unconstrained null slot absorbs task-irrelevant tokens, letting local slots focus on discriminative sign patterns.

To enforce temporal ordering, we parameterize centers via cumulative softmax over learnable logits $a = [a_0, \ldots, a_M]$:
\begin{equation}
\mu_m = \sum_{j=0}^{m-1} \frac{\exp(a_j)}{\sum_{k=0}^{M}\exp(a_k)}, \quad m = 1, \ldots, M,
\label{eq:ordered_centers}
\end{equation}
ensuring $0 < \mu_1 < \cdots < \mu_M < 1$. We then bound the $m$-th interval width in $(w_{\min}, w_{\max})$ via a learnable $b_m$:
\begin{equation}
w_m = w_{\min} + (w_{\max} - w_{\min})\sigma(b_m),
\label{eq:interval_width}
\end{equation}
where $\sigma(\cdot)$ is the sigmoid function and $w_{\min}, w_{\max}$ are preset bounds, defining $[l_m, r_m] = [\mu_m - w_m/2,\, \mu_m + w_m/2]$.

With normalized position $p_t = (t-1)/(T-1) \in [0, 1]$, we compute a soft temporal gate for the $m$-th interval:
\begin{equation}
I_{m,t} = \sigma\!\left(\frac{p_t - l_m}{\tau_I}\right) \sigma\!\left(\frac{r_m - p_t}{\tau_I}\right),
\label{eq:interval_membership}
\end{equation}
where $\tau_I$ is a temperature controlling boundary smoothness. The interval-constrained matching score for each local slot and the unconstrained null-slot score are given by:
\begin{equation}
\begin{aligned}
S_{m,t} &= I_{m,t} \exp\!\left(\frac{\operatorname{sim}(c_m, x_t)}{\tau_A}\right), \\
S_{\varnothing,t} &= \exp\!\left(\frac{\operatorname{sim}(c_{\varnothing}, x_t)}{\tau_A} + b_{\varnothing}\right),
\end{aligned}
\label{eq:matching_scores}
\end{equation}
where $\operatorname{sim}(\cdot, \cdot)$ is cosine similarity, $\tau_A$ is a temperature, and a learnable bias $b_{\varnothing}$ regulates null-slot competitiveness. 

Slots compete for each token via slot-wise normalization, followed by temporal normalization for attention weights:
\begin{equation}
r_{m,t} = \frac{S_{m,t}}{S_{\varnothing,t} + \sum_{j=1}^{M} S_{j,t}}, \quad
A_{m,t} = \frac{r_{m,t}}{\sum_{u=1}^{T} r_{m,u}}.
\label{eq:competitive_assignment}
\end{equation}
Finally, the $m$-th local representation is aggregated as:
\begin{equation}
L_m = \mathcal{N}_2\!\left(\sum_{t=1}^{T} A_{m,t} x_t\right),
\label{eq:local_token}
\end{equation}
where $\mathcal{N}_2(\cdot)$ denotes $\ell_2$-normalization. Together, the ordered intervals preserve temporal structure, while this Null-Slot Competition (NSC) promotes slot specialization and suppresses weakly matched tokens.

\paragraph{Global Representation via Local Fusion.}
To obtain the global representation, we introduce Learnable Local Fusion (LLF) to combine the ordered local representations $\{L_m\}_{m=1}^{M}$ with the normalized mean-pooled token feature:
\begin{equation}
G = \mathcal{N}_2\!\left(\mathcal{N}_2\!\left(\frac{1}{T}\sum_{t=1}^{T} x_t\right) + \sum_{m=1}^{M} \lambda_m L_m\right),
\label{eq:representation_fusion}
\end{equation}
where $\lambda_m$ is a learnable scalar weight for $L_m$. This residual-style fusion preserves holistic temporal context while adaptively emphasizing discriminative local patterns.

\paragraph{Transductive Prototype Refinement.}
In an $N$-way $K$-shot episode, we initialize each class $n \in \{1,\ldots,N\}$ with a global prototype $G_n^{(0)}$ and $M$ ordered local prototypes $\{L_{n,m}^{(0)}\}_{m=1}^{M}$ by averaging the global and per-slot local features of its $K$ support videos. Given unlabeled queries $\mathcal{Q}$ with features $(G_q, \{L_{q,m}\}_{m=1}^{M})$ for $q \in \mathcal{Q}$, OLC-TPR leverages $\mathcal{Q}$ to jointly refine all prototypes over $R$ iterations.

At iteration $r \in \{0, \ldots, R-1\}$, we compute the global and index-aligned local matching scores between each query $q$ and the prototypes of class $n$:
\begin{equation}
\begin{aligned}
S_{q,n}^{G,(r)} &= \operatorname{sim}\!\left(G_q, G_n^{(r)}\right), \\
S_{q,n}^{L,(r)} &= \sum_{m=1}^{M} \rho_m \operatorname{sim}\!\left(L_{q,m}, L_{n,m}^{(r)}\right),
\end{aligned}
\label{eq:global_local_matching}
\end{equation}
where $\rho_m$ is a learnable weight for slot $m$, and matching aligned slot indices preserves temporal correspondence. Applying Sinkhorn normalization independently to the global and local score matrices $S^{G,(r)}$ and $S^{L,(r)}$ yields class-balanced assignment matrices:
\begin{equation}
\begin{aligned}
\Pi^{G,(r)} &= \operatorname{Sinkhorn}\!\left(\frac{S^{G,(r)}}{\tau_{\mathrm{TPR}}}\right), \\
\Pi^{L,(r)} &= \operatorname{Sinkhorn}\!\left(\frac{S^{L,(r)}}{\tau_{\mathrm{TPR}}}\right),
\end{aligned}
\label{eq:sinkhorn_assignments}
\end{equation}
where $\tau_{\mathrm{TPR}}$ is the assignment temperature, and $\pi_{q,n}^{G,(r)}, \pi_{q,n}^{L,(r)}$ denote their $(q,n)$-th entries.

Visually similar signs often share overall posture or motion patterns and differ mainly in subtle, short-term articulatory cues that global representations tend to overlook. We thus enforce global--local consistency to guide global prototype updates via $\tilde{\pi}_{q,n}^{(r)} = \pi_{q,n}^{G,(r)}\pi_{q,n}^{L,(r)}$, suppressing queries that match only holistically, while updating local prototypes solely with $\pi_{q,n}^{L,(r)}$ to preserve temporally localized discriminability without global-level interference. Anchored to their support initializations, the prototypes are updated as:
\begin{equation}
\begin{aligned}
G_n^{(r+1)} &= \mathcal{N}_2\!\left(G_n^{(0)} + \beta \frac{\sum_{q} \tilde{\pi}_{q,n}^{(r)} G_q}{\sum_{q} \tilde{\pi}_{q,n}^{(r)} + \varepsilon}\right), \\
L_{n,m}^{(r+1)} &= \mathcal{N}_2\!\left(L_{n,m}^{(0)} + \beta \frac{\sum_{q} \pi_{q,n}^{L,(r)} L_{q,m}}{\sum_{q} \pi_{q,n}^{L,(r)} + \varepsilon}\right),
\end{aligned}
\label{eq:prototype_refinement}
\end{equation}
where $\beta$ scales the query term and $\varepsilon$ ensures numerical stability. 
Anchoring to $G_n^{(0)}$ and $L_{n,m}^{(0)}$ prevents prototype drift.

After $R$ iterations, we recompute matching scores with the refined prototypes and fuse them for classification:
\begin{equation}
S_{q,n} = S_{q,n}^{G,(R)} + \eta S_{q,n}^{L,(R)},
\label{eq:final_matching}
\end{equation}
where $\eta$ is a learnable scalar, yielding $\hat{y}_q = \arg\max_{n} S_{q,n}$. Notably, Sinkhorn refinement is inference-only; during episodic training, we optimize the learnable parameters on pre-refinement scores ($R=0$) by minimizing:
\begin{equation}
\mathcal{L}_{\mathrm{epi}} = \mathcal{L}_{\mathrm{cls}} + 0.3\,\mathcal{L}_{G} + 0.1\,\mathcal{L}_{\mathrm{margin}} + \mathcal{L}_{\mathrm{reg}},
\label{eq:stage2_loss}
\end{equation}
where $\mathcal{L}_{\mathrm{cls}}$ and $\mathcal{L}_{G}$ are cross-entropy losses on the fused and global matching scores, $\mathcal{L}_{\mathrm{margin}}$ is a hardest-negative margin loss, and $\mathcal{L}_{\mathrm{reg}}$ regularizes slot diversity and temporal intervals (details in Appendix~D).

\begin{table}[t]
\centering
\small
\setlength{\tabcolsep}{3.5pt}
\begin{tabular}{
@{}
>{\raggedright\arraybackslash}p{0.49\columnwidth}
ccc
@{}
}
\toprule
\textbf{Model}
& \textbf{50-way} & \textbf{100-way} & \textbf{200-way} \\
\midrule
VideoLLaMA3-7B~\shortcite{zhang2025videollama3} & \phantom{0}1.73 & \phantom{0}1.24 & \phantom{0}0.62 \\
InternVL3-8B-Instruct~\shortcite{zhu2025internvl3} & \phantom{0}4.23 & \phantom{0}2.40 & \phantom{0}0.87 \\
Qwen2.5-VL-7B-Instruct~\shortcite{bai2025qwen25vl} & \phantom{0}4.70 & \phantom{0}2.80 & \phantom{0}1.13 \\
Qwen-VL-Max~\shortcite{qwen2024qwenvlmax} & \phantom{0}5.33 & \phantom{0}2.33 & \phantom{0}1.00 \\
GPT-5.5~\shortcite{openai2026gpt55} & 25.67 & 16.67 & 11.33 \\
Gemini 3.5 Flash~\shortcite{kavukcuoglu2026gemini35} & 37.88 & 21.43 & 13.75 \\
\bottomrule
\end{tabular}
\caption{
Results of MLLMs on the zero-shot settings. 
}
\label{tab:mllm_zero_shot}
\end{table}

\begin{table*}[t]
\centering
\small
\setlength{\tabcolsep}{5.0pt}
\begin{tabular}{lcccccccccc}
\toprule
\multirow[c]{2}{*}[-0.8ex]{\textbf{Method}}
& \multicolumn{3}{c}{\textbf{50-way}}
& \multicolumn{3}{c}{\textbf{100-way}}
& \multicolumn{3}{c}{\textbf{200-way}}
& \multirow[c]{2}{*}[-0.8ex]{\textbf{Avg.}} 
\\

\cmidrule(lr){2-4}
\cmidrule(lr){5-7}
\cmidrule(lr){8-10}

& \textbf{1-shot} & \textbf{3-shot} & \textbf{5-shot}
& \textbf{1-shot} & \textbf{3-shot} & \textbf{5-shot}
& \textbf{1-shot} & \textbf{3-shot} & \textbf{5-shot}
\\
\midrule

ProtoNet~\citep{snell2017prototypical}
& 66.73 & 83.50 & 87.14
& 58.11 & 76.52 & 81.16
& 47.99 & 68.14 & 73.83
& 71.46 \\

LogReg~\citep{tian2020rethinking}
& 65.79 & 83.84 & 87.84
& 57.24 & 76.85 & 82.10
& 47.35 & 68.36 & 74.43
& 71.53 \\

LaplacianShot~\citep{ziko2020laplacian}
& 67.62 & 83.63 & 86.98
& 58.63 & 76.73 & 81.26
& 48.19 & 68.21 & 73.85
& 71.68 \\

TIM-ADM~\citep{boudiaf2020transductive}
& 73.90 & \underline{89.40} & \underline{91.96}
& 65.14 & \underline{82.92} & \underline{86.30}
& 53.74 & 74.14 & \underline{78.82}
& \underline{77.37} \\

OTAM~\citep{cao2020fewshot}
& 69.60 & 82.30 & 84.87
& 60.76 & 74.39 & 78.57
& 50.82 & 65.23 & 70.07
& 70.73 \\

TRX~\citep{perrett2021temporal}
& 67.97 & 83.94 & 87.49
& 59.31 & 77.04 & 81.98
& 49.84 & 68.50 & 74.58
& 72.29 \\

HyRSM~\citep{wang2022hybrid}
& \underline{74.44} & 86.85 & 89.23
& \underline{66.79} & 81.64 & 84.57
& \underline{58.06} & \underline{74.75} & 78.06
& 77.15 \\

PUTM~\citep{tian2023prototypes}
& 73.95 & 86.75 & 89.60
& 65.25 & 80.47 & 83.85
& 53.80 & 72.27 & 76.58
& 75.84 \\

TEAM~\citep{lee2025temporal}
& 70.35 & 84.11 & 87.08
& 62.14 & 77.61 & 82.18
& 52.05 & 69.26 & 74.88
& 73.30 \\

\midrule

\textbf{OLC-TPR (Ours)}
& \textbf{87.98} & \textbf{94.33} & \textbf{95.33}
& \textbf{79.96} & \textbf{89.62} & \textbf{90.76}
& \textbf{69.45} & \textbf{82.06} & \textbf{83.80}
& \textbf{85.92} \\

\textbf{Improvements}
& \textbf{+13.54} & \textbf{+4.93} & \textbf{+3.37}
& \textbf{+13.17} & \textbf{+6.70} & \textbf{+4.46}
& \textbf{+11.39} & \textbf{+7.31} & \textbf{+4.98}
& \textbf{+8.55} \\

\bottomrule
\end{tabular}
\caption{
Results on the \textbf{WLASL} dataset. 
Avg.\ denotes the mean across all evaluated configurations, and Improvements reports gains over the sub-optimal method.
All baselines are reproduced using the same offline features from the frozen LoRA-adapted VideoMAE.
The best and second-best results are bolded and underlined, respectively.
}
\label{tab:wlasl_results}
\end{table*}

\begin{table*}[t]
\centering
\small
\setlength{\tabcolsep}{5.0pt}
\begin{tabular}{lcccccccccc}
\toprule
\multirow[c]{2}{*}[-0.8ex]{\textbf{Method}}
& \multicolumn{3}{c}{\textbf{50-way}}
& \multicolumn{3}{c}{\textbf{100-way}}
& \multicolumn{3}{c}{\textbf{200-way}}
& \multirow[c]{2}{*}[-0.8ex]{\textbf{Avg.}} 
\\
\cmidrule(lr){2-4}
\cmidrule(lr){5-7}
\cmidrule(lr){8-10}
& \textbf{1-shot} & \textbf{3-shot} & \textbf{5-shot}
& \textbf{1-shot} & \textbf{3-shot} & \textbf{5-shot}
& \textbf{1-shot} & \textbf{3-shot} & \textbf{5-shot}
\\
\midrule

ProtoNet~\citep{snell2017prototypical}
& 87.91 & 94.50 & 95.70
& 83.23 & 91.63 & 93.32
& 78.40 & 88.25 & 90.62
& 89.28 \\

LogReg~\citep{tian2020rethinking}
& 87.95 & 94.98 & 96.23
& 83.41 & 92.38 & 94.08
& 78.73 & 89.12 & 91.38
& 89.81 \\

LaplacianShot~\citep{ziko2020laplacian}
& 88.21 & 94.45 & 95.54
& 83.54 & 91.65 & 93.28
& 78.57 & 88.28 & 90.62
& 89.35 \\

TIM-ADM~\citep{boudiaf2020transductive}
& \underline{93.26} & \underline{96.32} & \underline{96.93}
& \underline{89.71} & \underline{93.92} & \underline{95.02}
& \underline{85.05} & \underline{90.74} & \underline{92.30}
& \underline{92.58} \\

OTAM~\citep{cao2020fewshot}
& 88.35 & 93.39 & 95.30
& 83.47 & 90.40 & 92.39
& 78.65 & 86.69 & 89.26
& 88.66 \\

TRX~\citep{perrett2021temporal}
& 86.80 & 92.27 & 94.70
& 81.13 & 88.79 & 91.35
& 75.68 & 84.30 & 87.46
& 86.94 \\

HyRSM~\citep{wang2022hybrid}
& 91.62 & 95.69 & 96.20
& 87.62 & 93.41 & 94.02
& 83.21 & 90.35 & 91.75
& 91.54 \\

PUTM~\citep{tian2023prototypes}
& 92.02 & 95.25 & 95.98
& 88.04 & 93.08 & 94.28
& 83.55 & 89.64 & 91.02
& 91.43 \\

TEAM~\citep{lee2025temporal}
& 89.61 & 94.80 & 96.04
& 85.19 & 92.38 & 93.82
& 80.33 & 89.35 & 91.12
& 90.29 \\

\midrule

\textbf{OLC-TPR (Ours)}
& \textbf{96.44} & \textbf{97.64} & \textbf{97.79}
& \textbf{93.48} & \textbf{95.64} & \textbf{96.02}
& \textbf{89.80} & \textbf{92.77} & \textbf{93.39}
& \textbf{94.77} \\

\textbf{Improvements}
& \textbf{+3.18} & \textbf{+1.32} & \textbf{+0.86}
& \textbf{+3.77} & \textbf{+1.72} & \textbf{+1.00}
& \textbf{+4.75} & \textbf{+2.03} & \textbf{+1.09}
& \textbf{+2.19} \\

\bottomrule
\end{tabular}
\caption{Results on the \textbf{CNSL} dataset. }
\label{tab:cnsl_results}
\end{table*}

\section{Experiments}

\subsection{Experimental Setup}

\paragraph{Datasets.}
We evaluate OLC-TPR on WLASL~\citep{li2020word} and CNSL~\citep{jin2025cnsl}, two word-level SLR datasets for American Sign Language and Chinese National Sign Language, respectively. WLASL contains 2,000 glosses and 21,083 videos, whereas CNSL contains 6,707 glosses. For CNSL, we use only its 67,070 front-view videos.

\paragraph{Data Splits and Episodic Protocol.}
Each dataset is partitioned into disjoint base and novel gloss sets (see Appendix~A for split details); the base set is used for in-domain pretraining and episodic training of OLC-TPR, whereas the novel set is reserved for evaluation. Episodic training is conducted across $N\in\{50,100,200\}$ and $K\in\{1,3,5\}$ with one query video per gloss, while evaluation covers the same way--shot configurations with five query videos per gloss. For fair comparison, all few-shot methods are evaluated over 300 episodes per configuration using identical offline features, and we report the mean recognition accuracy (\%).

\paragraph{Implementation Details.}
For in-domain pretraining, we adapt an SSv2-pretrained VideoMAE-Base encoder on the base set using LoRA (rank $16$, $\alpha=32$) on the fused QKV and output projections, updating only LoRA, LayerNorm, and a temporary classification head under Eq.~(\ref{eq:adapt_loss}). Each video is sampled or padded to 64 frames across seven overlapping 16-frame windows (stride~8); five windows are randomly sampled during adaptation, while all seven are fed to the frozen encoder to extract $56\times768$ token sequences.
For episodic training, OLC-TPR uses $M=3$ ordered local slots, one null slot, and $R=7$ refinement iterations, trained with AdamW (learning rate $10^{-3}$, weight decay $10^{-4}$) for up to 20 epochs. Experiments run on two NVIDIA RTX 3090 GPUs (hyperparameters tuned on base classes; Appendix~D).

\subsection{Main Results}

\paragraph{Results of MLLMs.}\label{sec_exp_mllms}
We evaluate general-purpose MLLMs under zero-shot SLR on WLASL. As providing all support videos for many candidate glosses is impractical, each model receives one query video and an $N$-way candidate gloss list (Appendix~C). As shown in Table~\ref{tab:mllm_zero_shot}, the best model, Gemini 3.5 Flash, achieves only 37.88\%, 21.43\%, and 13.75\% accuracy under the 50-, 100-, and 200-way settings, respectively. These results reveal the limitations of current MLLMs in fine-grained sign recognition and motivate few-shot methods that exploit labeled support videos.

\paragraph{Results on WLASL and CNSL.}
As shown in Tables~\ref{tab:wlasl_results} and~\ref{tab:cnsl_results}, OLC-TPR ranks first across all 18 way--shot configurations. On WLASL, it reaches 85.92\% average accuracy, surpassing the strongest baseline (TIM-ADM) by 8.55 percentage points, with per-setting gains of 3.37--13.54 points. On CNSL, it attains 94.77\% average accuracy (+2.19 points over TIM-ADM at 92.58\%), with gains of 0.86--4.75 points. Notably, the gains are especially pronounced under 1-shot settings, reaching +11.39 and +4.75 points in 200-way 1-shot on WLASL and CNSL, respectively, confirming consistent effectiveness across datasets and large candidate sets.

\subsection{Ablation Studies}

\paragraph{Component Ablation.}
Table~\ref{tab:component_ablation} ablates key components of OLC-TPR on WLASL, where the full model achieves 85.92\%, outperforming the 71.93\% baseline by 13.99 points. Removing Null-Slot Competition (NSC) or Learnable Local Fusion (LLF) reduces accuracy by 1.26 and 1.48 points, respectively, confirming the benefit of filtering weakly relevant tokens and enriching global features. Disabling both global (G-Upd) and local (L-Upd) prototype updates causes the largest drop of 8.19 points. Notably, L-Upd alone outperforms G-Upd alone (85.46\% vs.\ 83.72\%), reflecting the stronger discriminability of ordered local prototypes under high-way competition, while jointly updating both performs best and confirms their complementarity.

\begin{table}[t]
\centering
\small
\setlength{\tabcolsep}{3.0pt}
\begin{tabular}{@{}c|cc|cc|cc@{}}
\toprule
\textbf{} & \textbf{NSC} & \textbf{LLF} & \textbf{G-Upd} & \textbf{L-Upd} & \textbf{Avg.} & \textbf{$\Delta$} \\
\midrule
1. & $\checkmark$ & $\checkmark$ & -- & -- & 77.73 & +\phantom{0}5.80 \\
2. & -- & $\checkmark$ & $\checkmark$ & $\checkmark$ & 84.66 & +12.73 \\
3. & $\checkmark$ & -- & $\checkmark$ & $\checkmark$ & 84.44 & +12.51 \\
4. & $\checkmark$ & $\checkmark$ & -- & $\checkmark$ & 85.46 & +13.53 \\
5. & $\checkmark$ & $\checkmark$ & $\checkmark$ & -- & 83.72 & +11.79 \\
6. & $\checkmark$ & $\checkmark$ & $\checkmark$ & $\checkmark$ & \textbf{85.92} & \textbf{+13.99} \\
\midrule
Baseline & -- & -- & -- & -- & 71.93 & -- \\
\bottomrule
\end{tabular}
\caption{
Component ablation of OLC-TPR. 
$\Delta$ denotes the improvement over baseline.
}
\label{tab:component_ablation}
\end{table}
\paragraph{Effect of Learnable Local Slots.}

\begin{figure}[t]
\centering
\includegraphics[width=\linewidth]{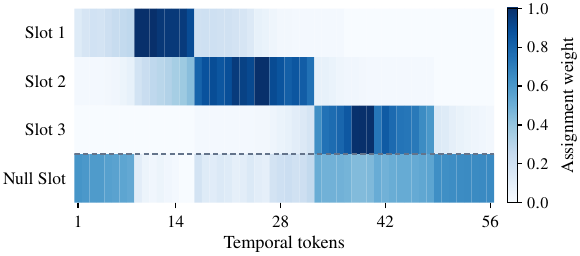}
\caption{Temporal weight of learned slots.}
\label{fig:query_visualization}
\end{figure}

Figure~\ref{fig:query_visualization} visualizes the assignment weights across the three ordered local slots and the null slot. The local slots specialize in sequential temporal segments while maintaining partial overlap for smooth transitions. Meanwhile, through competitive assignment, the null slot absorbs uninformative tokens, enabling the local slots to concentrate on discriminative motion segments.

\paragraph{Effect of Refinement Iterations.}

\begin{table}[t]
\centering
\small
\setlength{\tabcolsep}{12.0pt}
\begin{tabular}{@{}ccccc@{}}
\toprule
\textbf{$R$} & \textbf{1-shot} & \textbf{3-shot} & \textbf{5-shot} & \textbf{Avg.} \\
\midrule
0  & 66.50 & 82.42 & 85.88 & 77.73 \\
1  & 75.44 & 87.68 & 89.43 & 83.52 \\
3  & 79.02 & 89.39 & 90.70 & 85.58 \\
5  & 79.71 & 89.62 & \textbf{90.80} & 85.88 \\
7  & 79.96 & \textbf{89.62} & 90.76 & \textbf{85.92} \\
9  & 80.05 & 89.57 & 90.71 & 85.91 \\
11 & \textbf{80.09} & 89.50 & 90.66 & 85.87 \\
\bottomrule
\end{tabular}
\caption{
Effect of the number of refinement iterations. Avg.\ denotes the mean across all nine evaluation settings.
}
\label{tab:refinement_iterations}
\end{table}

Table~\ref{tab:refinement_iterations} evaluates the effect of refinement iterations $R$. The average accuracy increases from 77.73\% without refinement to 83.52\% after one iteration and peaks at 85.92\% with $R=7$. Increasing $R$ further provides no overall benefit, as the marginal 1-shot gains are offset by slight decreases under 3- and 5-shot settings. We therefore use $R=7$ in all experiments.

\begin{figure}[t]
    \centering
    \includegraphics[width=\linewidth]{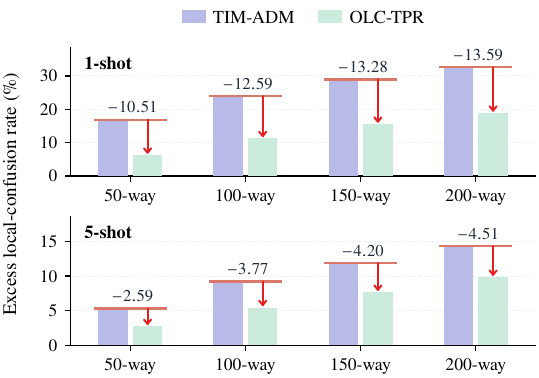}
    \caption{
    Excess local-confusion rates on WLASL.
    }
    \label{fig:local_confusion_reduction}
\end{figure}

\paragraph{Mitigation of Local Confusion.}
Revisiting our diagnosis in \S~\ref{sec_failure_diagnosis}, Figure~\ref{fig:local_confusion_reduction} shows that OLC-TPR substantially lowers the excess local-confusion error rate on WLASL over TIM-ADM. From 50- to 200-way, the error reduction widens from 10.51 to 13.59 percentage points in 1-shot and from 2.59 to 4.51 points in 5-shot, demonstrating stronger resistance to fine-grained local confusion as the candidate set expands.

\section{Related Work}

\subsection{Sign Language Recognition}
Recent isolated SLR studies primarily learn representations tailored to the visual and linguistic properties of signs, including gloss-semantic modeling in NLA-SLR~\citep{zuo2023natural}, skeleton cue extraction in VSNet~\citep{li2025vsnet}, self-supervised RGB pretraining in SignRep~\citep{wong2025signrep}, and cross-view invariant learning~\citep{shen2025crossview}. Despite strong in-vocabulary performance, these methods assume a closed gloss set with abundant training videos per class. In contrast, we address few-shot recognition of novel glosses from scarce labeled examples over large candidate sets.

\subsection{Few-Shot Video Recognition}
Inductive methods match videos via temporal alignment~\citep{cao2020fewshot}, relational or set cues~\citep{perrett2021temporal,wang2022hybrid,lee2025temporal}, or compound prototypes~\citep{huang2024matching}, while \citet{xian2022generalized} study generalized few-shot video benchmarks. Transductive methods further leverage unlabeled queries via label propagation, mutual-information maximization, or aligned prototype refinement~\citep{ziko2020laplacian,boudiaf2020transductive,nguyen2022inductive,tian2023prototypes}. However, prior work mostly targets low-way action recognition or relies on holistic transductive assignments. OLC-TPR instead addresses high-way few-shot SLR by pairing global and ordered local representations with local-guided prototype refinement.

\section{Conclusion}

We study high-way few-shot SLR over large gloss sets, showing that larger candidate sets aggravate top-rank displacement and local confusion while challenging current MLLMs. We propose OLC-TPR, pairing global and ordered local representations with local-guided transductive prototype refinement. It achieves consistent gains across 50-, 100-, and 200-way settings on WLASL and CNSL, especially at 200-way 1-shot, and markedly reduces local-confusion errors. Currently, OLC-TPR targets isolated signs with batched transductive inference; extending it to continuous signing and online or imbalanced query streams remains future work.

\section*{Acknowledgments}
We are grateful for the efforts and time of the reviewers and the committee. 
This work was supported in part by the National Natural Science Foundation of China under Grant 62476232, Grant 62076211, and in part by First Batch of Projects for the 2025 ``Intergovernmental International Science, Technology and Innovation Cooperation'' of the National Key Research and Development Program of China under Grant 2025YFE0121700.

\bibliography{aaai2027}

\clearpage
\def\arxivincludeappendix{}
\appendix
\section*{Appendix}

\section{Data Splits and Episodic Protocol}

\subsection{Data Splits}
WLASL~\citep{li2020word} is divided into 1,800 base glosses with 19,083 videos and 200 novel glosses with 2,000 videos. CNSL~\citep{jin2025cnsl} is divided into 6,507 base glosses with 65,069 videos and 200 novel glosses with 2,000 videos. For each dataset, the base and novel gloss sets are disjoint. 

The base data are used for LoRA-based adaptation of VideoMAE and episodic training of OLC-TPR, while the novel data are reserved exclusively for episodic evaluation.

\begin{figure}[hb]
    \centering
    \includegraphics[width=0.92\linewidth]{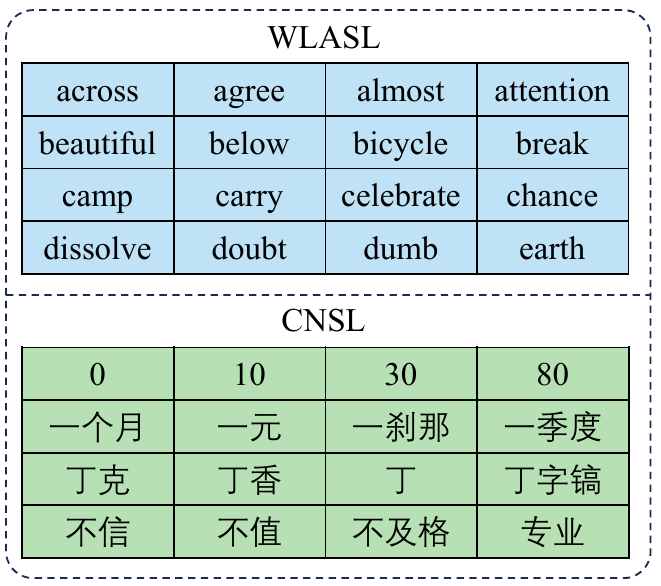}
    \caption{Examples of novel glosses from both datasets.}
    \label{fig:novel_gloss_examples}
\end{figure}

A subset of the novel glosses from both datasets is illustrated in Figure~\ref{fig:novel_gloss_examples}.
The complete novel-gloss lists for WLASL and CNSL will be released alongside our code.

\subsection{Episodic Protocol}

For each episode, we first randomly sample $N$ novel glosses from the novel split to form the candidate class set. For each sampled gloss, we then randomly select $K$ videos for the support set and additional non-overlapping videos for the query set. During episodic training, we sample episodes across $N\in\{50,100,200\}$ and $K\in\{1,3,5\}$ with one query video per gloss, whereas evaluation uses the same nine way--shot configurations with five query videos per gloss. For each evaluation configuration, all methods are evaluated on the same 300 randomly sampled episodes using identical $56\times768$ offline temporal-token features extracted by the same frozen LoRA-adapted VideoMAE encoder. We report the mean accuracy across all evaluation episodes.

\section{Excess Local-Confusion Error Rate}
\label{sec:excess_local_confusion}

We provide the formal definition of the excess local-confusion error rate used in our diagnostic analyses. Let $\hat y_q$ and $y_q$ denote the model prediction and ground-truth class of query $q$, respectively. For candidate class $n$, let $\mathbf{x}^{s}_{n,k,j}$ denote the token at temporal position $j$ of its $k$-th support video. We form a support-derived class prototype sequence by averaging tokens across the $K$ support videos:
\begin{equation}
\mathbf{S}_{n,j}
=
\operatorname{Norm}\left(
\frac{1}{K}
\sum_{k=1}^{K}
\mathbf{x}^{s}_{n,k,j}
\right),
\qquad
j=1,\ldots,T.
\label{eq:class_token_prototype}
\end{equation}
Each prototype token $\mathbf{S}_{n,j}$ therefore summarizes the support tokens of class $n$ at temporal position $j$.

Given query tokens $\{\mathbf{Q}_i\}_{i=1}^{T}$ and prototype tokens $\{\mathbf{S}_{n,j}\}_{j=1}^{T}$, we compute local similarity via symmetric Chamfer matching~\citep{kordopatis2019visil}:
\begin{equation}
\begin{aligned}
L(q,n)
=
\frac{1}{2}\Bigg[
&\frac{1}{T}
\sum_{i=1}^{T}
\max_{1\leq j\leq T}
\cos\left(\mathbf{Q}_i,\mathbf{S}_{n,j}\right)
\\
&+
\frac{1}{T}
\sum_{j=1}^{T}
\max_{1\leq i\leq T}
\cos\left(\mathbf{Q}_i,\mathbf{S}_{n,j}\right)
\Bigg],
\end{aligned}
\label{eq:local_chamfer}
\end{equation}
where $T=56$. For each misclassified query $q$, we define:
\begin{equation}
H_{\mathrm{pred}}(q)
=
\mathbb{I}\!\left[
L(q,\hat y_q)
\geq
L(q,y_q)
\right],
\label{eq:pred_confusion}
\end{equation}
where $\mathbb{I}[\cdot]$ denotes the indicator function. Thus, $H_{\mathrm{pred}}(q)=1$ whenever the predicted class is at least as locally similar to the query as the ground-truth class.

To discount chance matches, we sample 20 negative classes $\{c_r\}_{r=1}^{20}$ (excluding $\hat y_q$ and $y_q$) and compute:
\begin{equation}
H_{\mathrm{rand}}(q)
=
\frac{1}{20}
\sum_{r=1}^{20}
\mathbb{I}\!\left[
L(q,c_r)
\geq
L(q,y_q)
\right].
\label{eq:random_confusion}
\end{equation}

The uncorrected local-confusion error rate is computed as
\begin{equation}
R_{\mathrm{pred}}
=
\frac{100}{N_q}
\sum_{q=1}^{N_q}
\mathbb{I}\!\left[
\hat y_q\neq y_q
\right]
H_{\mathrm{pred}}(q),
\label{eq:observed_confusion}
\end{equation}
where $N_q$ denotes the total number of query videos evaluated under the corresponding way--shot setting. The corresponding random-match baseline is
\begin{equation}
R_{\mathrm{rand}}
=
\frac{100}{N_q}
\sum_{q=1}^{N_q}
\mathbb{I}\!\left[
\hat y_q\neq y_q
\right]
H_{\mathrm{rand}}(q).
\label{eq:random_confusion_rate}
\end{equation}

Finally, the excess local-confusion error rate is defined as
\begin{equation}
R_{\mathrm{excess}}
=
R_{\mathrm{pred}}
-
R_{\mathrm{rand}}.
\label{eq:excess_confusion}
\end{equation}
This metric measures the proportion of all queries whose classification errors are associated with locally similar predicted classes beyond the random-match baseline.

\begin{figure}[t]
    \centering
    \includegraphics[width=1\linewidth]{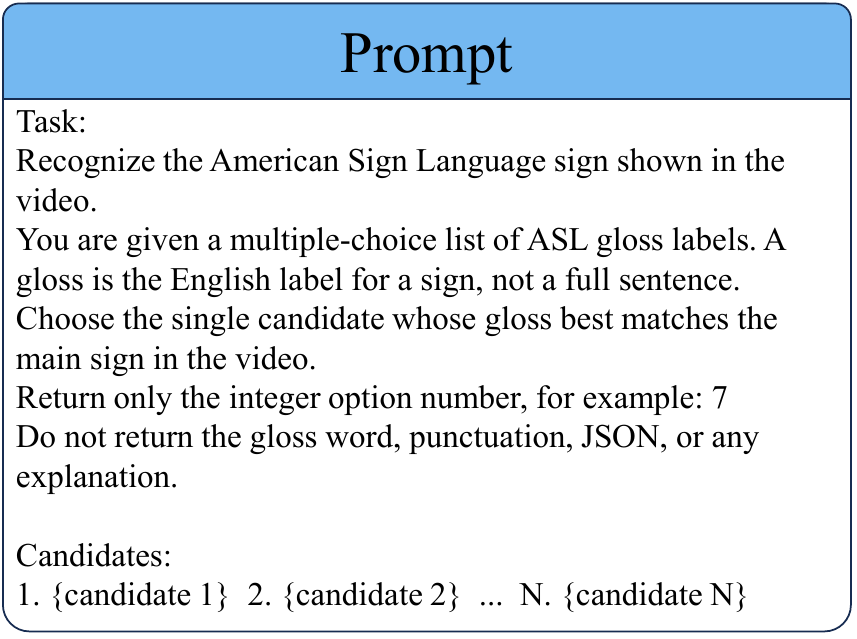}
    \caption{Prompt template used for MLLM evaluation.}
    \label{fig:mllm_prompt}
\end{figure}

\section{Prompt for MLLM Evaluation}

For zero-shot evaluation on WLASL, we sample multiple episodes and report average accuracy. In each $N$-way episode, $N$ candidate glosses are sampled from the novel split, and one video from these glosses is selected as the query. Each MLLM receives only the query video and a multiple-choice prompt listing the $N$ candidate gloss labels, without labeled support videos or in-context demonstrations. We use comparable prompts across models with minor format adaptations; each prompt briefly defines ``gloss,'' asks for the best-matching candidate, and requires only the option index for reliable parsing (Figure~\ref{fig:mllm_prompt}).

\section{Implementation Details}

\subsection{In-Domain Pretraining}

We initialize VideoMAE-Base with weights pretrained on Something-Something V2 (SSv2) and adapt it in a supervised manner using only base-class videos. Videos from novel glosses are strictly excluded from this stage. Identical adaptation settings are used for WLASL and CNSL.

LoRA is inserted into the fused \texttt{qkv} projection and attention-output \texttt{proj} layer of each of the 12 Transformer blocks, with rank $r=16$, scaling factor $\alpha=32$, and a dropout rate of 0.05. During adaptation, only the LoRA parameters, LayerNorm parameters, and a temporary base-class classification head with a dropout rate of 0.1 are optimized, while all remaining backbone parameters are frozen.

Each video is sampled or padded to 64 frames and divided into seven overlapping 16-frame windows with a stride of 8 frames. During adaptation, five of the seven windows are randomly selected, whereas all seven windows are used for validation and offline feature extraction. After spatial pooling, each window yields eight temporal tokens. Concatenating the tokens from all seven windows produces the video representation
$\mathbf{X}_i\in\mathbb{R}^{56\times768}$.

Let $\mathbf{z}_t$ denote the classification logits of temporal token $t$, and let $\widetilde{T}$ be the number of tokens used during adaptation. Defining $\mathcal{I}_y$ as the top $25\%$ of tokens with the highest logits for ground-truth class $y$, the adaptation loss is:
\begin{equation}
\begin{aligned}
\mathcal{L}_{\mathrm{Global}}
&=
\operatorname{CE}\left(
\frac{1}{\widetilde{T}}
\sum_{t=1}^{\widetilde{T}}
\mathbf{z}_t,
y
\right),\\
\mathcal{L}_{\mathrm{Top25\%}}
&=
\operatorname{CE}\left(
\frac{1}{|\mathcal{I}_y|}
\sum_{t\in\mathcal{I}_y}
\mathbf{z}_t,
y
\right),\\
\mathcal{L}
&=
\mathcal{L}_{\mathrm{Global}}
+
\frac{1}{2}\mathcal{L}_{\mathrm{Top25\%}}.
\end{aligned}
\label{eq:videomae_adaptation_loss}
\end{equation}

We train the encoder for up to 45 epochs using AdamW with a weight decay of 0.05. The learning rate is linearly warmed up from $10^{-4}$ to $3\times10^{-4}$ over the first three epochs and subsequently cosine-decayed to $5\times10^{-7}$. Mixed-precision training is conducted on two NVIDIA RTX 3090 GPUs, with a batch size of one per GPU and four-step gradient accumulation, yielding an effective batch size of 8. We apply gradient clipping with a maximum norm of 5.0 and early stopping with a patience of 10 epochs. After adaptation, the temporary classification head is discarded, and the encoder is frozen to extract offline temporal token features.

\subsection{OLC-TPR Training}

OLC-TPR is trained episodically on offline features from the frozen LoRA-adapted encoder using the pre-refinement objective $\mathcal{L}_{\mathrm{epi}} = \mathcal{L}_{\mathrm{cls}} + 0.3\,\mathcal{L}_{G} + 0.1\,\mathcal{L}_{\mathrm{margin}} + \mathcal{L}_{\mathrm{reg}}$, which combines fused and global cross-entropy losses, a hardest-negative margin loss, and slot diversity and interval regularization. It uses $M=3$ ordered local slots, one null slot, and $R=7$ inference-only refinement iterations, and is optimized via AdamW (learning rate $10^{-3}$, weight decay $10^{-4}$) for up to 20 epochs, with 300 training and 100 validation episodes per epoch (early-stopping patience of 5).

We set $\beta=5.0$, initialize the learnable scalar $\eta$ to 0.2, and set $\tau_A=0.07$, $\tau_I=0.04$, and $\tau_{\mathrm{TPR}}=0.05$. Similarity logits are scaled by 10, and the main experiments use seed 42. All hyperparameters ($M$, $R$, temperatures, $\beta$, and width bounds $w_{\min}, w_{\max}$) are chosen on a fixed set of 6,000 base-class episodes, keeping novel classes strictly for evaluation. At inference, Sinkhorn normalization forms the positive kernel $\exp(S/\tau_{\mathrm{TPR}})$ and iteratively normalizes rows and columns to uniform query marginals ($1$) and class marginals ($|\mathcal{Q}|/N$).

\section{Additional Experimental Results}

\subsection{Cross-Dataset Transferability of OLC-TPR}

\begin{table}[t]
\centering
\small
\renewcommand{\arraystretch}{1.1}
\setlength{\tabcolsep}{8pt}
\begin{tabular}{lcc}
\toprule
\multirow{2}{*}{\textbf{Training Dataset}}
& \multicolumn{2}{c}{\textbf{Evaluation Dataset}} \\
\cmidrule(lr){2-3}
& \textbf{WLASL} & \textbf{CNSL} \\
\midrule
WLASL & \textbf{85.92} & 92.43 \\
CNSL  & 82.78 & \textbf{94.78} \\
\bottomrule
\end{tabular}
\caption{
Cross-dataset transferability of OLC-TPR between WLASL and CNSL (nine-setting average accuracy, \%).
}
\label{tab:cross_dataset}
\end{table}

\begin{table*}[t]
\centering
\small
\renewcommand{\arraystretch}{1.20}
\setlength{\tabcolsep}{11.0pt}
\begin{tabular}{ccccccccccc}
\toprule
\multirow[c]{2}{*}[-0.8ex]{$\boldsymbol{M}$}
& \multicolumn{3}{c}{\textbf{50-way}}
& \multicolumn{3}{c}{\textbf{100-way}}
& \multicolumn{3}{c}{\textbf{200-way}}
& \multirow[c]{2}{*}[-0.8ex]{\textbf{Avg.}}
\\
\cmidrule(lr){2-4}
\cmidrule(lr){5-7}
\cmidrule(lr){8-10}
& \textbf{1-shot} & \textbf{3-shot} & \textbf{5-shot}
& \textbf{1-shot} & \textbf{3-shot} & \textbf{5-shot}
& \textbf{1-shot} & \textbf{3-shot} & \textbf{5-shot}
\\
\midrule
0
& 79.32 & 90.31 & 91.84
& 68.48 & 83.48 & 85.18
& 56.38 & 73.66 & 76.62
& 78.36
\\
1
& 86.25 & 93.45 & 94.46
& 77.65 & 88.16 & 89.42
& 66.22 & 79.84 & 81.90
& 84.15
\\
2
& 87.38 & 94.06 & 95.03
& 79.24 & 89.10 & 90.35
& 68.33 & 81.26 & 83.15
& 85.32
\\
3
& 87.98 & 94.33 & \textbf{95.33}
& 79.96 & 89.62 & 90.76
& 69.45 & 82.06 & \textbf{83.80}
& 85.92
\\
4
& \underline{88.00} & \textbf{94.39} & \textbf{95.33}
& \underline{80.05} & \underline{89.64} & \underline{90.78}
& \textbf{69.59} & \textbf{82.10} & \underline{83.79}
& \underline{85.96}
\\
5
& \textbf{88.08} & \underline{94.36} & \underline{95.32}
& \textbf{80.08} & \textbf{89.65} & \textbf{90.82}
& \underline{69.52} & \underline{82.08} & \underline{83.79}
& \textbf{85.97}
\\
\bottomrule
\end{tabular}
\caption{
Effect of the number of ordered local slots $M$ on \textbf{WLASL}.
Avg.\ denotes the mean accuracy across all nine configurations; best and second-best results are bolded and underlined, respectively.
}
\label{tab:local_slot_ablation}
\end{table*}

\begin{table*}[t]
\centering
\small
\renewcommand{\arraystretch}{1.15}
\setlength{\tabcolsep}{11.0pt}
\begin{tabular}{ccccccccccc}
\toprule
\multirow[c]{2}{*}[-0.8ex]{$\boldsymbol{\beta}$}
& \multicolumn{3}{c}{\textbf{50-way}}
& \multicolumn{3}{c}{\textbf{100-way}}
& \multicolumn{3}{c}{\textbf{200-way}}
& \multirow[c]{2}{*}[-0.8ex]{\textbf{Avg.}}
\\
\cmidrule(lr){2-4}
\cmidrule(lr){5-7}
\cmidrule(lr){8-10}
& \textbf{1-shot} & \textbf{3-shot} & \textbf{5-shot}
& \textbf{1-shot} & \textbf{3-shot} & \textbf{5-shot}
& \textbf{1-shot} & \textbf{3-shot} & \textbf{5-shot}
\\
\midrule
0.25
& 78.78 & 90.70 & 92.84
& 70.84 & 85.78 & 88.35
& 61.48 & 78.60 & 82.04
& 81.05
\\
0.50
& 81.80 & 92.15 & 93.98
& 73.74 & 87.40 & 89.44
& 64.07 & 80.25 & 83.05
& 82.87
\\
1.00
& 84.53 & 93.19 & 94.81
& 76.46 & 88.65 & 90.29
& 66.56 & 81.44 & 83.74
& 84.41
\\
2.00
& 86.19 & 93.77 & 95.14
& 78.12 & 89.19 & 90.60
& 68.05 & 81.94 & 84.01
& 85.22
\\
3.00
& 86.66 & 93.88 & 95.22
& 78.65 & 89.34 & 90.67
& 68.50 & 82.05 & \textbf{84.04}
& 85.45
\\
4.00
& \underline{86.90} & \underline{93.94} & \underline{95.25}
& \underline{78.90} & \underline{89.39} & \underline{90.68}
& \underline{68.69} & \underline{82.07} & \underline{84.03}
& \underline{85.54}
\\
5.00
& \textbf{87.02} & \textbf{93.96} & \textbf{95.26}
& \textbf{79.02} & \textbf{89.39} & \textbf{90.70}
& \textbf{68.79} & \textbf{82.08} & 84.01
& \textbf{85.58}
\\
\bottomrule
\end{tabular}
\caption{
Effect of the query contribution coefficient $\beta$ in prototype refinement on \textbf{WLASL}.
}
\label{tab:beta_ablation}
\end{table*}

To assess the cross-dataset transferability of OLC-TPR, we train its learnable parameters on the base-class features of one dataset and directly evaluate the resulting model on novel-class episodes from the other dataset. Each target dataset uses features extracted by its own LoRA-adapted VideoMAE encoder. During cross-dataset evaluation, all learned OLC-TPR parameters are kept fixed, while the class prototypes are initialized and transductively refined using the support and query videos from each target episode.

As shown in Table~\ref{tab:cross_dataset}, OLC-TPR trained on WLASL achieves 92.43\% on CNSL, a drop of only 2.35 percentage points below the in-domain result (94.78\%). Conversely, training on CNSL and evaluating on WLASL reaches 82.78\%, compared with 85.92\% in-domain. These modest performance drops demonstrate that the learned local-slot construction and transductive prototype-refinement mechanisms generalize effectively across dataset-specific offline feature spaces.

\subsection{Effect of the Number of Ordered Local Slots}

We examine the effect of the number of ordered local slots $M$ on WLASL by varying $M$ from 0 to 5 while keeping all other settings fixed. When $M=0$, the entire local branch (local slots, null slot, local matching, and local refinement) is removed, and recognition relies solely on the global branch. For $M\geq1$, the model pairs $M$ ordered local slots with one additional null slot (excluded from $M$).

As shown in Table~\ref{tab:local_slot_ablation}, introducing the local branch consistently improves recognition across all way--shot settings. Increasing $M$ from 0 to 1 raises the average accuracy from 78.36\% to 84.15\%, demonstrating the importance of localized representations for distinguishing visually similar candidate glosses. Raising $M$ to 2 and 3 further lifts average accuracy to 85.32\% and 85.92\%, confirming that multiple ordered slots capture complementary patterns.

Performance largely saturates beyond $M=3$. Although $M=5$ reaches 85.97\%, it exceeds $M=3$ by only 0.05 percentage points while introducing additional matching and prototype overhead; we therefore adopt $M=3$.

\subsection{Effect of the Query Contribution Coefficient} \label{sec:beta_ablation}

We investigate the effect of the query contribution coefficient $\beta$ in prototype refinement on WLASL while keeping all other settings fixed. This coefficient controls the weight of query features relative to support-initialized prototypes during each refinement step. A small $\beta$ limits the influence of the unlabeled query distribution, whereas a larger value allows the refined prototypes to incorporate more information from confidently assigned queries.

As shown in Table~\ref{tab:beta_ablation}, performance consistently improves as $\beta$ increases. Increasing $\beta$ from 0.25 to 1.0 raises the average accuracy from 81.05\% to 84.41\%, indicating that sufficient query participation is important for transductive prototype refinement. Further increasing $\beta$ to 2.0 and 3.0 improves the average accuracy to 85.22\% and 85.45\%, respectively. The gain gradually saturates at larger values, reaching 85.54\% at $\beta=4.0$ and 85.58\% at $\beta=5.0$. We therefore adopt $\beta=5.0$ in all main experiments.

\subsection{Evaluation under Imbalanced Query Distributions}
\label{sec:imbalanced_query}

To evaluate robustness when the class-balanced query assumption is violated, we construct imbalanced episodes by sampling 1--5 query videos per candidate gloss at random and report the nine-setting average accuracy. Class-wise query counts are hidden from all models, and OLC-TPR retains the same uniform Sinkhorn prior.

\begin{table}[t]
\centering
\small
\renewcommand{\arraystretch}{1.1}
\setlength{\tabcolsep}{10pt}
\begin{tabular}{lcc}
\toprule
\textbf{Method} & \textbf{WLASL} & \textbf{CNSL} \\
\midrule
ProtoNet & 71.89 & 89.24 \\
LogReg & 71.55 & 89.74 \\
LaplacianShot & 71.54 & 89.25 \\
TIM-ADM & 71.58 & 86.88 \\
OTAM & 70.84 & 88.69 \\
TRX & 72.36 & 86.98 \\
HyRSM & \underline{76.92} & \underline{91.55} \\
PUTM & 74.27 & 90.69 \\
TEAM & 73.32 & 90.31 \\
\midrule
OLC-TPR (w/o Refinement) & 77.72 & 92.24 \\
\textbf{OLC-TPR (Ours)} & \textbf{79.50} & \textbf{92.63} \\
\bottomrule
\end{tabular}
\caption{
Average accuracy (\%) under imbalanced queries.
}
\label{tab:imbalanced_query}
\end{table}

As shown in Table~\ref{tab:imbalanced_query}, transductive baselines that heavily rely on class balance degrade markedly under query imbalance (e.g., TIM-ADM drops from 77.37\% to 71.58\% on WLASL and from 92.58\% to 86.88\% on CNSL). In contrast, OLC-TPR still ranks first on both WLASL (79.50\%, +2.58 points over the strongest baseline HyRSM) and CNSL (92.63\%, +1.08 points over HyRSM). Moreover, OLC-TPR outperforms its no-refinement variant (77.72\% / 92.24\%) by 1.78 and 0.39 percentage points, confirming that local-guided prototype refinement remains effective under unknown, imbalanced query distributions.

\subsection{Multi-Seed Evaluation and Confidence Intervals}
\label{sec:multi_seed}

To verify statistical reliability, we conduct three independent training runs (random seeds 42, 43, and 44) for the top-performing methods on WLASL and CNSL, evaluating each run over 300 test episodes per configuration. Table~\ref{tab:multi_seed} reports the mean accuracy and 95\% confidence intervals (CIs) across seeds. OLC-TPR exhibits low run-to-run variance ($\pm 0.172$ on WLASL and $\pm 0.071$ on CNSL) and maintains a substantial, statistically reliable margin over all strong baselines.

\begin{table}[t]
\centering
\small
\renewcommand{\arraystretch}{1.1}
\setlength{\tabcolsep}{7pt}
\begin{tabular}{lcc}
\toprule
\textbf{Method} & \textbf{WLASL} & \textbf{CNSL} \\
\midrule
TIM-ADM & 77.41 $\pm$ 0.103 & 92.57 $\pm$ 0.152 \\
HyRSM & 76.88 $\pm$ 0.342 & 91.38 $\pm$ 0.751 \\
PUTM & 75.96 $\pm$ 0.082 & 91.36 $\pm$ 0.179 \\
\midrule
\textbf{OLC-TPR (Ours)} & \textbf{85.94 $\pm$ 0.172} & \textbf{94.79 $\pm$ 0.071} \\
\bottomrule
\end{tabular}
\caption{
Multi-seed accuracy (\%) $\pm$ 95\% CIs (three runs).
}
\label{tab:multi_seed}
\end{table}

\subsection{Ablations on Slot Parameterization and Refinement Mechanism}
\label{sec:slot_refinement_ablations}

We further isolate the contributions of learnable ordered slots and local-guided refinement on WLASL (Table~\ref{tab:slot_and_refinement_ablation}). Compared with simpler local-representation alternatives, OLC-TPR outperforms simple segment-wise temporal pooling by 3.64 points (85.92\% vs.\ 82.28\%), fixed uniform temporal partitions by 1.26 points (84.66\%), unordered learnable slots by 1.17 points (84.75\%), and fixed uniform interval centers by 0.58 points (85.34\%). Regarding temporal robustness, same-gloss videos with varying signing speeds (duration ratios of 1.07--1.87) exhibit slot-center shifts within 5.43\%; under $\pm 5\%$ and $\pm 10\%$ temporal shifts, Slots~1--3 maintain cosine similarities of 0.993/0.996/0.992 and 0.974/0.986/0.965, respectively.

For the refinement mechanism, generic prototype refinement raises accuracy from 77.73\% ($R=0$) to 84.73\%, while local-guided refinement in OLC-TPR further improves average accuracy to 85.92\% (+1.19 points). Furthermore, shot-wise analysis shows that global prototype updates (\texttt{G-Upd}) improve all shot settings (+0.90 in 1-shot, +0.34 in 3-shot, and +0.13 in 5-shot), whereas multiplying global assignment probabilities $\pi_{q,n}^{G,(r)}$ into local prototype updates consistently degrades accuracy across all shots ($-0.51$ in 1-shot, $-0.65$ in 3-shot, and $-0.68$ in 5-shot). This confirms that local assignments should guide global updates while local prototypes should be updated independently.

\begin{table}[t]
\centering
\small
\renewcommand{\arraystretch}{1.1}
\setlength{\tabcolsep}{7pt}
\begin{tabular}{lc}
\toprule
\textbf{Variant} & \textbf{Avg.} \\
\midrule
\multicolumn{2}{l}{\emph{Local Representation Design}} \\
Simple segment-wise temporal pooling & 82.28 \\
Fixed uniform temporal partitions & 84.66 \\
Unordered learnable slots & 84.75 \\
Fixed uniform interval centers & 85.34 \\
\midrule
\multicolumn{2}{l}{\emph{Refinement Mechanism}} \\
OLC-TPR (w/o Refinement) & 77.73 \\
Generic prototype refinement & 84.73 \\
\midrule
\textbf{OLC-TPR (Full)} & \textbf{85.92} \\
\bottomrule
\end{tabular}
\caption{
Slot and refinement ablations on WLASL.
}
\label{tab:slot_and_refinement_ablation}
\end{table}

\begin{table*}[t]
\centering
\small
\renewcommand{\arraystretch}{1.1}
\setlength{\tabcolsep}{12pt}
\begin{tabular}{lrrrr}
\toprule
\textbf{Method} & \textbf{50-way} & \textbf{100-way} & \textbf{200-way} & \textbf{Avg.} \\
\midrule
ProtoNet & 3.87 & 7.61 & 15.18 & 8.89 \\
LogReg & 85.99 & 102.22 & 104.07 & 97.42 \\
LaplacianShot & 8.50 & 17.56 & 27.27 & 17.78 \\
TIM-ADM & 105.59 & 100.84 & 98.20 & 101.54 \\
OTAM & 8,703.78 & 35,942.33 & 143,093.09 & 62,579.73 \\
TRX & 181.13 & 607.42 & 2,208.81 & 999.12 \\
HyRSM & 37.89 & 123.77 & 457.20 & 206.29 \\
PUTM & 6,033.74 & 6,550.19 & 16,247.79 & 9,610.57 \\
TEAM & 60.99 & 179.51 & 580.37 & 273.62 \\
\midrule
OLC-TPR ($R=0$) & 13.93 & 21.65 & 38.24 & 24.60 \\
\textbf{OLC-TPR ($R=7$)} & \textbf{42.44} & \textbf{50.25} & \textbf{67.07} & \textbf{53.25} \\
\bottomrule
\end{tabular}
\caption{
Per-episode inference latency (ms) on WLASL.
}
\label{tab:inference_latency}
\end{table*}

\subsection{Inference Efficiency, Few-Shot MLLM, Background Sensitivity, and TEAM Diagnosis}
\label{sec:additional_diagnostics}

\paragraph{Inference Efficiency.}
Table~\ref{tab:inference_latency} reports per-episode inference latency across 50-, 100-, and 200-way settings on WLASL. As the candidate set expands $4\times$ from 50- to 200-way, pairwise temporal-alignment baselines scale steeply (e.g., OTAM from 8,703.78\,ms to 143,093.09\,ms, TRX from 181.13\,ms to 2,208.81\,ms, HyRSM from 37.89\,ms to 457.20\,ms, and TEAM from 60.99\,ms to 580.37\,ms). In contrast, OLC-TPR ($R=7$) scales mildly from 42.44\,ms to 67.07\,ms with an average latency of 53.25\,ms (24.60\,ms at $R=0$), remaining substantially faster than LogReg (97.42\,ms), TIM-ADM (101.54\,ms), HyRSM (206.29\,ms), TEAM (273.62\,ms), TRX (999.12\,ms), PUTM (9,610.57\,ms), and OTAM (62,579.73\,ms). Although lightweight global-only baselines such as ProtoNet (8.89\,ms) and LaplacianShot (17.78\,ms) run faster, they trail OLC-TPR by over 14 percentage points in average WLASL accuracy.

\paragraph{Few-Shot MLLM Evaluation.}
To complement the zero-shot evaluation in the main paper, we evaluate GPT-5.5 under the WLASL 50-way 1-shot setting, where it achieves 53.33\% accuracy and trails OLC-TPR (87.98\%) by 34.65 percentage points.

\paragraph{Null-Slot Behavior under Background Variation.}
To test whether the null slot responds to background clutter, we segment signers on WLASL using DeepLabV3-ResNet50 and replace the backgrounds with park, office, and living-room scenes. The proportion of tokens receiving high null-slot assignment weights ($\geq 0.75$) increases from 60.91\% to 66.48\%, confirming that the null slot actively absorbs background-induced uninformative tokens.

\paragraph{Failure Diagnosis on TEAM.}
Repeating our failure diagnosis on the recent baseline TEAM~\citep{lee2025temporal} reveals the same trend: from 50- to 200-way on WLASL, excess local-confusion error rises from 12.78\% to 23.32\% (1-shot) and from 5.84\% to 12.89\% (5-shot).

\subsection{Qualitative Slot-Level Analysis on Visually Similar Glosses}
\label{sec:qualitative_pairs}

Table~\ref{tab:qualitative_pairs} reports cosine similarities between visually similar cross-class video pairs from WLASL using the global feature versus individual ordered local slots. While global representations assign high similarity to these competing sign pairs (0.77--0.86), specific ordered slots yield markedly lower similarity (e.g., Slot~3 for \emph{if}/\emph{suppose}, Slot~1 for \emph{character}/\emph{cop}, and Slots~1 and 3 for \emph{bet}/\emph{chance}), demonstrating that ordered local representations isolate subtle, short-term articulatory cues obscured by global pooling.

\begin{table}[t]
\centering
\small
\renewcommand{\arraystretch}{1.1}
\setlength{\tabcolsep}{5.5pt}
\begin{tabular}{lcccc}
\toprule
\textbf{Sign Pair} & \textbf{Global} & \textbf{Slot 1} & \textbf{Slot 2} & \textbf{Slot 3} \\
\midrule
\emph{if} / \emph{suppose} & 0.8609 & 0.8285 & 0.9038 & \textbf{0.7665} \\
\emph{character} / \emph{cop} & 0.8114 & \textbf{0.6374} & 0.7377 & 0.8208 \\
\emph{bet} / \emph{chance} & 0.7711 & 0.6068 & 0.7341 & \textbf{0.5764} \\
\bottomrule
\end{tabular}
\caption{
Cross-class cosine similarity on visually similar WLASL pairs (lowest per pair in bold).
}
\label{tab:qualitative_pairs}
\end{table}

\end{document}